\documentclass[11pt,letterpaper]{article}
\usepackage[margin=1in,headheight=15pt]{geometry}
\usepackage{amsmath,amssymb,booktabs,graphicx,tabularx,xcolor,tikz}
\usepackage{caption,multicol}
\usepackage{fancyhdr}
\usepackage[raggedright]{titlesec}
\usepackage[unicode,colorlinks=true]{hyperref}
\definecolor{navy}{HTML}{030650}
\definecolor{linkblue}{HTML}{1673B1}
\definecolor{valcyan}{HTML}{1A9EBA}
\definecolor{ink}{HTML}{202737}
\definecolor{mist}{HTML}{ECF8FB}
\definecolor{sea}{HTML}{007F99}
\newcommand{\papertitle}{SherryOmni: How Far Can One GPU Take You?}
\hypersetup{allcolors=linkblue,
pdftitle={\papertitle{} Parameter-Efficient Adaptation of Qwen4 for Spoken Dialogue},
pdfauthor={Jos\'e Carlos Garc\'ia Ortega, Marta Barea-Sep\'ulveda}}
\fancypagestyle{firstpage}[fancy]{%
  \fancyhead{}%
}
\titlelabel{\thetitle.\quad}
\titlespacing*{\section}{0pt}{2.8ex plus .5ex minus .4ex}{1.6ex plus .2ex}
\titlespacing*{\subsection}{0pt}{2.4ex plus .4ex minus .3ex}{1.2ex plus .2ex}
\titlespacing*{name=\section,numberless}{0pt}{2ex plus .4ex minus .3ex}{1ex plus .2ex}
\titleformat{name=\section,numberless}{\normalfont\normalsize\bfseries\raggedright}{}{0pt}{}
\titleformat*{\subsection}{\normalfont\normalsize\bfseries\raggedright}

\newcolumntype{L}{>{\raggedright\arraybackslash}X}
\newcommand{\low}{\texttt{low}}
\newcommand{\high}{\texttt{high}}

\newcommand{\key}[1]{\textbf{#1}}
\newcommand{\figref}[1]{\hyperref[#1]{Fig.~\ref*{#1}}}
\newcommand{\tabref}[1]{\mbox{\hyperref[#1]{Table~\ref*{#1}}}}
\newcommand{\eqnref}[1]{\mbox{\hyperref[#1]{Eq.~(\ref*{#1})}}}
\newcommand{\utterance}[1]{\guillemotleft{\itshape #1}\guillemotright}
\newcommand{\instruction}[1]{``\textit{#1}''}
\ExplSyntaxOn
\NewDocumentCommand{\artifactid}{mm}{
  \par\noindent
  \parbox[t]{.33\linewidth}{\raggedright\footnotesize\bfseries #1}\hfill
  \parbox[t]{.65\linewidth}{
    \ttfamily\fontsize{8.5}{10}\selectfont\noindent\color{black!85}
    \int_compare:nNnTF {\tl_count:n {#2}} > {32}
      {
        \int_set:Nn \l_tmpa_int {\int_div_truncate:nn {\tl_count:n {#2}} {2}}
        \tl_range:nnn {#2} {1} {\l_tmpa_int} \\
        \tl_range:nnn {#2} {\l_tmpa_int + 1} {-1}
      }
      {#2}
  }
  \par
}
\ExplSyntaxOff
\newcommand{\breakpage}{\par}
\newcommand{\paperrule}{{\color{black!55}\hrule height .4pt}}
\newcommand{\abstractheading}[1]{%
  \textbf{\MakeUppercase{#1}}\par\vspace{7pt}%
  \paperrule\vspace{6pt}%
}
\begin{document}
\newgeometry{margin=1in,top=.75in,bottom=.75in,headheight=15pt}
\thispagestyle{firstpage}
\enlargethispage{6pt}
{\small\noindent\textit{Research Article}\hfill Preprint December 2026\par}
\vspace{4pt}
\paperrule
\begin{center}
{\Large\bfseries\color{black}\papertitle}\\[6pt]
{\large\color{black} Parameter-Efficient Adaptation of Qwen4 for Spoken Dialogue}\\[9pt]
{\large Jos\'e Carlos Garc\'ia Ortega\textsuperscript{1,*}
\qquad Marta Barea-Sep\'ulveda\textsuperscript{1}}\\[5pt]
\textsuperscript{1}\,Valendra Tech S.L., Jerez de la Frontera, C\'adiz, 11407, Spain
\end{center}
\noindent
\begin{minipage}[t]{.29\linewidth}
\small\raggedright
\abstractheading{Article info}
\textit{Keywords}\\[2pt]
Spoken dialogue\\
Parameter-efficient adaptation\\
Speech-language models\\
Streaming speech synthesis\\
Qwen4-35B-A3B
\end{minipage}\hfill%
\begin{minipage}[t]{.665\linewidth}
\small
\abstractheading{Abstract}
Can a model answer spoken reasoning questions yet misunderstand
\utterance{What is your name?} We adapted 14.95 million speech interface parameters
on one RTX PRO 6000 Blackwell GPU, keeping a previously adapted
Qwen4-35B-A3B frozen. SherryOmni 1.0 processes continuous speech without
an intermediate transcript and voices only the visible answer. The BF16,
FP8 and NVFP4 builds share the final acoustic checkpoint, transfer210
at step 1,000. At low reasoning effort the first BF16 run answered 938/1,000 BBH,
418/455 OpenBookQA and 234/300 MMSU development questions correctly in
native vLLM-Omni. On 273 additional Spanish banking requests, it classified
262 correctly from speech and 263 from text. Before fusion, preserving
text and audio order raised BBH from 771 to 933 correct with the same
weights. In a separate matched comparison, NVFP4 reduced storage by
54.4\% but scored 920/1,000 on BBH versus 937/1,000 for BF16.
Short utterances remained difficult. Low effort improved two short
probes but raised median text completion time from 183 to 580 ms.
In three scripted browser turns, playback began 1.39 to 2.41 seconds
after speech ended. On eight synthetic weather requests, function
selection improved from four to eight correct, with seven exact city matches.
These diagnostics do not establish broad gains.
\end{minipage}\par
\vspace{8pt}
\paperrule

\setlength{\multicolsep}{4pt}
\begin{multicols}{2}
\raggedcolumns
\section{Introduction}
When a Spanish speaker asked \utterance{?`C\'omo te \mbox{llamas?}}, an early version
of our model could transcribe the words but answered as if the speaker
had introduced themselves. This distinction between recognition and
response selection motivated our study. Can we teach a frozen language
model to respond to speech by updating only the interface that supplies
its input embeddings?

We had one 96 GB GPU. We used it first to train the interface and later
to serve the model. The budget excludes pretraining the component
models and the earlier adaptation of the language backbone. We compare
two acoustic rates, test whether matching a text teacher improves
held-out answers, and examine decisions that depend on the speaker's
role or the available functions. We report the effects of serving
choices separately: changing the order of text and audio alone moved
BBH accuracy by 16.2 percentage points.

SherryTalker can voice a committed prefix while Qwen4 is still writing.
This reduces the wait for speech (\figref{fig:streaming-overlap}), but a
listener saying \utterance{right} may be encouraging the speaker to finish rather
than asking to interrupt. We therefore distinguish overlap and cancellation
from the ability to decide who should speak next.
\end{multicols}

\noindent\begin{minipage}{\textwidth}
 \scriptsize\raggedright
 \setlength{\parskip}{2pt}
 \paperrule
 \vspace{6pt}
 This research article from \mbox{\textbf{Valendra Tech S.L.}}
 (Jerez de la Frontera, C\'adiz, 11407, Spain) is a December 2026 preprint
 on single-GPU adaptation for spoken dialogue.\par
 \textbf{Corresponding author:} Jos\'e Carlos Garc\'ia Ortega\textsuperscript{*},
 co-founder \mbox{(\href{mailto:jose@valendra.tech}{jose@valendra.tech})}.\par
 \textbf{Co-author:} Dra. Marta Barea-Sep\'ulveda, co-founder
 \mbox{(\href{mailto:marta@valendra.tech}{marta@valendra.tech})}.\par
 \textbf{Abbreviations:}
 BBH, BIG-Bench Hard\,\textperiodcentered{}
 BF16, bfloat16\,\textperiodcentered{}
 CTC, connectionist temporal classification\,\textperiodcentered{}
 FP32, 32-bit float\,\textperiodcentered{}
 GPU, graphics processing unit\,\textperiodcentered{}
 LoRA, low-rank adaptation\,\textperiodcentered{}
 MINDS-14, Multilingual Intent Detection from Speech\,\textperiodcentered{}
 MMSU, VoiceBench's spoken multiple-choice task\,\textperiodcentered{}
 OBQA, OpenBookQA\,\textperiodcentered{}
 PCM, pulse-code modulation\,\textperiodcentered{}
 RMS, root mean square\,\textperiodcentered{}
 SD-QA, Spoken Dialectal Question Answering\,\textperiodcentered{}
 SNR, signal-to-noise ratio.\par
\end{minipage}\par

\restoregeometry
\setlength{\parskip}{3.5pt}
\linespread{.975}\selectfont
\twocolumn[{%
\begin{minipage}{\textwidth}
\captionsetup{type=figure}
\centering
\begin{tikzpicture}[x=1.65cm,y=.64cm,font=\small]
\draw[ink!40] (0,0)--(7.566,0);
\draw[navy,line width=4pt] (0,1)--(7.566,1);
\draw[valcyan,line width=4pt] (.643,0)--(7.566,0);
\draw[sea,dashed] (.643,-.45)--(.643,1.35);
\node[above] at (0,1.1) {Request};
\node[above] at (7.566,1.1) {Final text};
\node[below] at (.643,-.3) {First PCM: 0.643 s};
\node[below] at (7.566,-.3) {7.566 s};
\node[fill=white,text=navy] at (4,1) {Text generation};
\node[fill=white,text=sea] at (4,0) {6.923 s of text generation remaining};
\end{tikzpicture}
\caption{One warm typed turn in the earlier prototype. Audio arrived while
Qwen4 was still writing. We did not measure physical playback.}
\label{fig:streaming-overlap}
\vspace*{12pt}
\end{minipage}\par
}]

\section{Continuous speech interface}
\begin{figure*}[!t]
\centering
\begin{tikzpicture}[x=1cm,y=1cm,every node/.style={font=\small},
 block/.style={rounded corners=3pt,draw=valcyan,fill=mist,align=center,
 minimum height=1.02cm,inner sep=6pt},flow/.style={->,thick,draw=ink}]
\node[block] (a) at (0,0) {16 kHz\\speech};
\node[block] (b) at (3.2,0) {FastConformer\\rank-8 updates};
\node[block] (c) at (7.0,0) {Pair frames\\SwiGLU projector};
\node[block,draw=sea,fill=sea!7] (d) at (11.1,0) {Frozen Qwen4\\35B-A3B};
\draw[flow] (a)--(b);\draw[flow] (b)--(c);\draw[flow] (c)--(d);
\node[block] (e) at (11.1,-1.85) {Visible answer};
\node[block] (f) at (7.0,-1.85) {SherryTalker\\16 codebooks};
\node[block] (g) at (3.2,-1.85) {Code2Wav\\24 kHz};
\draw[flow] (d)--(e);\draw[flow] (e)--(f);\draw[flow] (f)--(g);
\node[align=center] at (0,-1.85) {Speech\\output};
\draw[flow] (g.west)--(.8,-1.85);
\end{tikzpicture}
\caption{Data flow for a spoken turn. Scoring stops at the visible answer.
Typed turns bypass the acoustic encoder. The audio generator receives no
private reasoning tokens.}
\label{fig:spoken-turn}
\end{figure*}
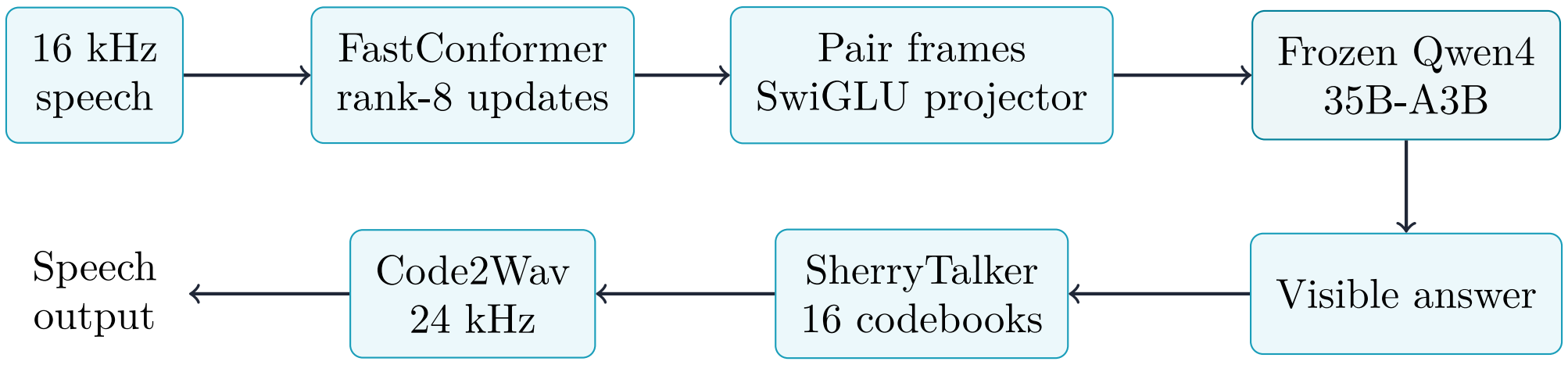

SpeechGPT explores discrete units for spoken dialogue \cite{speechgpt}.
Qwen3-Omni separates reasoning and acoustic generation \cite{omni}.
SherryOmni uses continuous inputs and incremental synthesis of visible
text (\figref{fig:spoken-turn}). We evaluate the interaction between these
paths with streaming and interruption probes, and evaluate speech
comprehension separately.

\key{Encoder.} We use the encoder of Cohere Transcribe 2.0 \cite{cohere}
with its feature extractor on mono 16 kHz PCM. The encoder has
1,973,569,024 parameters before adaptation. Its 48 layers produce
1,280-dimensional states at a nominal 12.5 Hz. For the query, key, value
and output maps of each attention layer \cite{attention} we add a low-rank residual
\cite{lora}, $Wx+2BAx$, with rank eight and zero-initialized $B$.
The 192 residuals have $192\cdot 2\cdot 1280\cdot 8=3{,}932{,}160$
parameters. Neither the transcription decoder nor CTC predictions are
inputs to the language model.

\key{Projector.} Consecutive states are concatenated. A missing final
partner is padded with zeros. Let $R_d$ be learned RMS normalization
of width $d$ with $\epsilon=10^{-6}$. For a stacked frame $x$, we use
\eqnref{eq:projector-branches}, \eqnref{eq:projector-gate}, and \eqnref{eq:projector-output}.
\begin{align}
 \left[\begin{smallmatrix}g\\v\end{smallmatrix}\right]
 &=W_1R_{2560}(x),\quad g,v\in\mathbb R^{1536}
 \label{eq:projector-branches}\\
 h&=\mathrm{SiLU}(g)\odot v
 \label{eq:projector-gate}\\
 z&=0.0115\,R_{2048}\bigl(W_2R_{1536}(h)\bigr)
 \label{eq:projector-output}
\end{align}
Both matrices are bias-free. The projector has 11,016,192 parameters
including the three normalization vectors. The first training stage thus
updates 14,948,352 parameters. Frame pairing halves the temporal rate.
The gated projection preserves the resulting sequence length.

\key{Backbone.} We use a BF16 Qwen4-35B-A3B language backbone \cite{qwen}
from our earlier merged, pre-identity 40k checkpoint. It includes prior
adaptation. ``Frozen'' refers to the experiments here, not to an untouched
public checkpoint. Each $z$ replaces an audio placeholder embedding at
prefill. The parallel $n$-gram lookup still sees constant placeholder IDs.
All 40 expert groups reside on the GPU. The $n$-gram table resides in host
memory. Parameter counts for the language model exclude the speech modules.

\breakpage
\subsection{Streaming and interruption in vLLM-Omni}
\key{Historical two-worker prototype.} The first worker runs Qwen4 and emits
cumulative prefixes of the visible answer. The second worker receives
the newly committed text and synthesizes speech while Qwen4 continues
decoding. This interface lets us reuse a pretrained speech generator
without coupling it to Qwen4's hidden states. It also limits the information
available to the generator: a prefix may end before the punctuation that
would determine the intonation of a phrase.

SherryTalker uses the Talker and Code2Wav components of Qwen3-Omni
\cite{omni}. A learned speaker vector selects one of six voices. The
Talker predicts 16 acoustic codebooks and Code2Wav produces mono 24 kHz
audio. The client drains a bounded audio queue independently of text
generation. The speech worker handles one active turn at a time.

\key{When the user speaks.} The input path continues to accept microphone
frames during speech output. When the voice gate triggers an interruption,
the runtime requests cancellation and instructs the client to clear queued
audio. Turn identifiers prevent late chunks from the cancelled turn from
entering the new response. The next utterance becomes a new input to
Qwen4. The gate can detect speech before the model knows what it means.

\begin{table}[!htb]
\centering\footnotesize
\setlength{\tabcolsep}{3pt}
\caption{Local WebSocket measurements on one Blackwell
server. First audio denotes the first PCM block. The clear signal marks
a request to discard audio, not the instant the loudspeaker falls silent.}
\label{tab:interactive}
\begin{tabularx}{\linewidth}{@{}Lr@{}}
\toprule
Observation with S320 & Server time\\
\midrule
First audio after loading, typed request &8.35 s\\
First audio, short typed requests, warm &394--438 ms\\
First audio, long typed request &643 ms\\
Final text, same long request &7,566 ms\\
Clip start to clear, 48 replays (median / p95) &63 / 297 ms\\
\bottomrule
\end{tabularx}
\end{table}

\key{What the user can interrupt.} On the long turn, the first PCM block arrived
6.92 seconds before text completion. Because typed requests bypass speech
capture and endpoint detection, \tabref{tab:interactive} measures only
the output path. In the replay experiment (Section~\ref{sec:replay}),
a clear signal preceded each new speech segment. We observed no binary audio
between clear and the next input commit. This check cannot detect sound
already buffered by a device or identify stale packets after the commit.

\key{Remaining gap.} Full-duplex systems such as Moshi \cite{moshi}
model simultaneous speech streams. Our runtime overlaps capture and
playback, but Qwen4 does not yet interpret the incoming stream while
deciding whether to continue, yield or revise its current answer.

\breakpage
\section{Training protocol}
\vspace{-8pt}% Tighten the pair of headings where the section opens directly with a subsection.
\subsection{Alignment by transcription}
We sample 24,000 recordings without replacement from LibriSpeech
\texttt{train-clean-100} \cite{libri}, using seed 13661 on sorted IDs.
The diagnostic set contains one recording from each of 32 randomly selected
\texttt{dev-clean} speakers, disjoint from training speakers. This small
panel is a drift check, not an estimate of word error rate.

We ask the model to transcribe each utterance in English and minimize
teacher-forced cross-entropy over the lowercased transcript and end token.
We average four per-utterance losses per update for 6,000 AdamW updates.
The learning-rate scales for the projector and low-rank residuals are
$2\cdot10^{-4}$ and $2\cdot10^{-5}$, respectively. For step $s$ in a
run of length $S$, the common multiplier $m$ is given by \eqnref{eq:learning-rate}.
\begin{equation}
 m=\min(1,s/w)[0.55+0.45\cos(\pi s/S)]
 \label{eq:learning-rate}
\end{equation}
Here $w=150$. We use weight decay 0.01 and clip the global gradient norm
at 1. The run peaked at 77.21 GiB allocated on one NVIDIA RTX PRO 6000
Blackwell Server Edition.

\key{Cost accounting.} The 6,000 alignment updates took 19,919.58 seconds.
At EUR 2.50 per hour this run represents EUR 13.83, or 3.8\% of the
estimated server rental window through December 24. Section~9 accounts for the time between
runs as well as the training intervals.

\subsection{Distribution matching on teacher prefixes}
We freeze the adapted encoder and train only the projector. The same
language weights serve as both text teacher and audio student. For a
written question and its synthetic rendering, we greedily extend the text
prompt under \low{} effort, stopping at a special-token boundary or after
63 prefix tokens. The model scores up to 64 next-token positions under
both modalities, conditioning on the \emph{same} teacher prefix.
There is no gradient through the teacher.

BLSP-KD \cite{blspkd} is closely related: it aligns next-token
distributions for speech and text inputs using knowledge distillation.
It additionally studies a continuous integrate-and-fire adapter for
token-level input alignment and partial LoRA in the language model.
Our primary experiment instead uses the existing fixed-rate acoustic
representation, freezes the language model and minimizes a top-128
Jensen--Shannon objective over response positions on a shared teacher
trajectory. It does not use BLSP-KD's token-level input loss.

At position $i$, let $K_i$ be the teacher's 128 highest-logit tokens.
We restrict both logit vectors to $K_i$, divide by 1.2 and normalize
separately to obtain $p_i$ and $q_i$. With $m_i=(p_i+q_i)/2$, we minimize
\begin{equation}
 \mathcal L=\frac{1}{2n}\sum_{i=1}^{n}
 [D_{\rm KL}(p_i\Vert m_i)+D_{\rm KL}(q_i\Vert m_i)]
 \label{eq:distillation-loss}
\end{equation}
The objective in \eqnref{eq:distillation-loss} ignores probability mass outside
the selected support.
Unlike on-policy cross-modal distillation \cite{cord}, the primary
experiment does not sample the student's own prefix. It tests local
distribution alignment along a text trajectory, not free-running equivalence.

We use 256 then 1,024 distinct English questions in two runs of 64 and
256 updates. Stage two starts from the first run's projector with a fresh
optimizer. Both use four utterances per step, rate scale $5\cdot10^{-6}$
and $w=8$ with the schedule above. We denote the cumulative checkpoints
by S64 and S320. The training questions, not benchmark answers, condition
the teacher. The \hyperlink{reproduction-details}{Reproduction details} section
describes selection and synthesis.

\subsection{Training dynamics}
\begin{figure*}[!t]
\centering
\includegraphics[width=\linewidth]{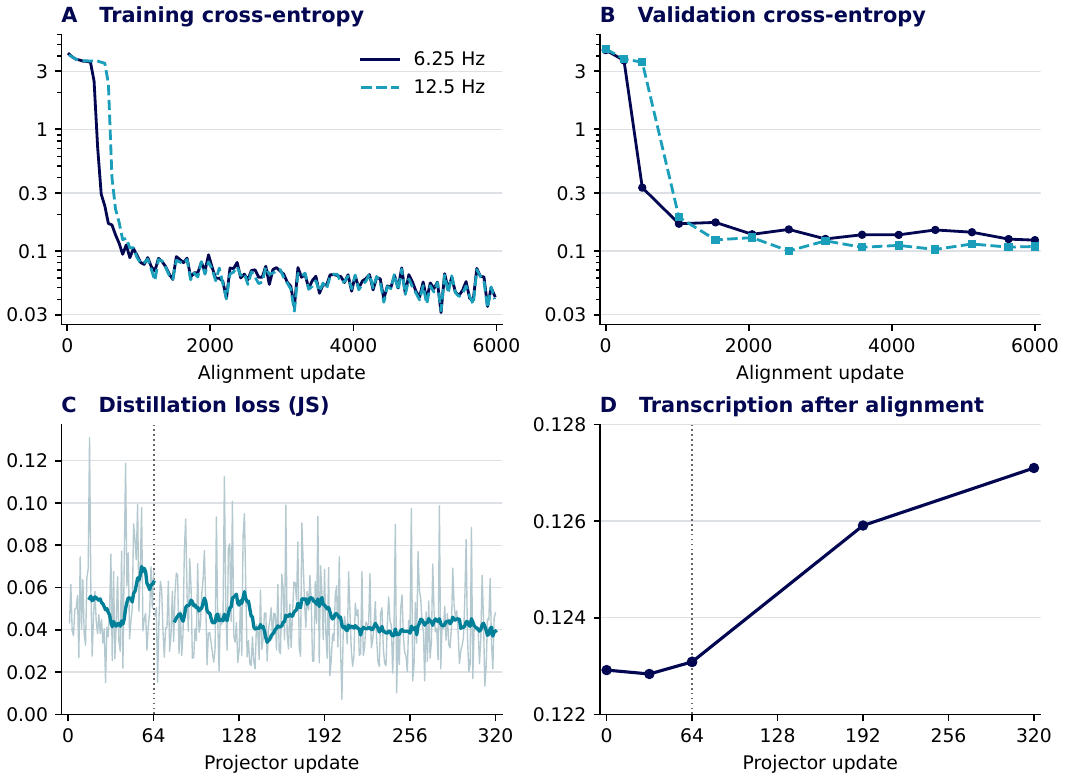}
\caption{Losses from two alignment runs and two consecutive projector
runs. \textbf{A:} non-overlapping means of 50 updates at their midpoints.
\textbf{B:} all 14 validation measurements per rate on the same 32 recordings.
Both upper panels use logarithmic vertical axes. \textbf{C:} per-update mean
Jensen--Shannon divergence over four utterances (thin) and its trailing
16-update mean (thick). \textbf{D:} transcription cross-entropy on the validation
panel, with an expanded linear scale. The dotted line marks the optimizer
restart after update 64. Lines between validation points guide the eye.}
\label{fig:loss}
\end{figure*}

\key{Temporal resolution.} At update 512, validation cross-entropy was
0.332 at 6.25 Hz and 3.555 at 12.5 Hz (\figref{fig:loss}). By update 1,536
the ordering had reversed. The full-rate run finished at 0.1090 versus 0.1229 for paired
frames, yet it answered two fewer BBH pilot questions and eight fewer
OBQA questions correctly (Section~6.1). We kept the lower rate, which
also halves the number of acoustic positions for long inputs.

\key{Objective mismatch.} In the 256-update continuation, mean training
divergence was 0.0473 over the first 32 updates and 0.0406 over the last
32. Over the same run, validation transcription loss rose from 0.1231
to 0.1271. The training windows contain different questions, so this
comparison cannot establish improved generalization. We evaluate the
resulting checkpoints on spoken questions directly.

\breakpage
\section{Evaluation design}
VoiceBench \cite{voicebench} includes both open responses and constrained
answers. We study three constrained tasks. We use ``BBH'' to mean the
four spoken categories in VoiceBench, not the complete text BIG-Bench
Hard suite. Each category contains 250 items. OpenBookQA (OBQA) has 455
spoken items. MMSU here is the 3,074-item VoiceBench collection, not
another benchmark with the same acronym. We do not report an overall
VoiceBench score or leaderboard position.

\key{Paired measures.} For a fixed set of items, let $T$ and $A$ denote
the indices answered correctly from reference text and from speech,
respectively. We report accuracy $|A|/N$ and conditional retention
$R=|A\cap T|/|T|$. The latter does not credit new audio-only successes.
For example, S320 on OBQA retains 411 of 439 text successes and adds five
audio-only successes. The net gap of 23 hides 28 lost answers. Retention
is a property of the task and the chosen text control, not a measure of
identical reasoning traces.

\key{Scoring.} We use the upstream BBH and multiple-choice evaluators
with a strict variant in which an unrecognized response is incorrect
instead of receiving a random guess. For the three final English audio
scores there were zero random fallbacks. For paired comparisons, $w$
counts newly correct and $\ell$ newly incorrect items. We give descriptive
two-sided exact McNemar probabilities
\begin{equation}
 p=\min\left(1,\;2^{1-w-\ell}\sum_{j=0}^{\min(w,\ell)}
 \binom{w+\ell}{j}\right)
 \label{eq:mcnemar}
\end{equation}
The probabilities in \eqnref{eq:mcnemar} are unadjusted item-level summaries.
Repeated prompt selection and
shared templates make them inappropriate as confirmatory tests.

\key{Inference.} We decode greedily in clean sessions with up to 768
reasoning positions including forced closure and a 64-token visible
answer budget. The \low{} and \high{} conditions change the native
reasoning setting, not those caps. OBQA and MMSU are zero-shot. BBH
receives a fixed 12-example text context, 522 tokens, with no normalized
question-body matches to scored items. The baseline uses category-specific
answer formats. Our focused variant also routes a name instruction to
the sports category using dataset metadata. No names, transcripts or
reference answer fragments from the evaluated item are supplied to the
audio model. The focus change was chosen after inspecting errors.

\key{MMSU selection.} We exclude 192 reserved questions and 60 previously
used pilot items, then check overlap with prior material and remove
duplicates. This yields 2,747 eligible recordings, or 89.4\% of the
collection. We use the first 300 in shuffled order to compare effort and
run \high{} on the remaining 2,447. The initial 300 occur once in the
aggregate. This is a filtered development subset. Section~\ref{sec:sealed}
reports the reserved questions separately under a fixed protocol.

\breakpage
\section{Historical development results}
\subsection{Changing weights under fixed instructions}
\begin{table*}[!t]
\centering\small
\caption{Counts at \low{} effort, before sports focus. The cascade uses a
separate Cohere transcription step. Dashes denote unavailable or
inapplicable observations.}
\label{tab:aligned}
\begin{tabular}{lrrrr}
\toprule
&\multicolumn{2}{c}{BBH, 1,000 items}&\multicolumn{2}{c}{OBQA, 455 items}\\
\cmidrule(lr){2-3}\cmidrule(lr){4-5}
Input / checkpoint & Correct & Retained / 976 & Correct & Retained / 439\\
\midrule
Reference text &976&---&439&---\\
Transcribe then answer &---&---&431&428\\
Aligned (6,000) &902&888&418&412\\
S64 &902&889&422&417\\
S320 &909&896&416&411\\
\bottomrule
\end{tabular}
\end{table*}

S320 increases BBH retention from 90.98\% to 91.80\%. The change in
accuracy is small: 28 wins versus 21 losses ($p=0.392$). On the 840 items
outside the initial 160-item panel the difference is only two
($22/20$, $p=0.878$). S64 has the best direct-audio OBQA result in
\tabref{tab:aligned}, but still trails the cascade by nine answers.
Development transcription loss increases from 0.12292 to 0.12309 and
0.12710 at S64 and S320. Neither transcription loss nor BBH alone would
select the best OBQA checkpoint.

\subsection{Changing instructions without changing weights}
Before focus, S320 gets 246 adjective-order, 239 navigation, 176 sports
and 248 web-of-lies items right. Sports accounts for 74 of the 91 errors.
We add the following instruction only to sports questions:
\begin{quote}\small
\instruction{Pay attention to the exact name you hear. Identify the person independently
of the action, then check whether the action fits their sport.}
\end{quote}
Sports rises from 176 to 216 correct ($57$ wins, $17$ losses), accounting
for the entire 40-item BBH improvement. A complete replay reproduces all
1,000 final answers of the assembled focused run. This checks repeatability,
not generalization. A uniform instruction that conditionally mentions sports
reaches 92.90\% with the upstream scorer, compared with 94.90\% for explicit
routing. Its internal parser counted 927 instead of 929. We use the
upstream result. This comparison also changes answer-format wording.

In a separate literal-name probe, only 104 of 250 responses match the
expected name exactly. On the other 146 items, focused plausibility
judgments are still correct 123 times. Exact extraction and successful
classification can diverge. These observations cannot establish that the
instruction improves phonetic recognition itself.

\breakpage
\subsection{Changing reasoning effort}
\begin{table}[!tb]
\centering\footnotesize
\setlength{\tabcolsep}{2.25pt}
\caption{Within-task comparisons using S320. Forced denotes reaching the
reasoning closure rule, not a scoring fallback.}
\label{tab:reasoning-effort}
\begin{tabular}{@{}lrrrrrr@{}}
\toprule
Task & $N$ & Low & High & $w/\ell$ & Exact $p$ & \shortstack[r]{Forced\\(high)}\\
\midrule
BBH, focused &1,000&949&955&25/19&0.4514&13\\
OBQA &455&416&428&17/5&0.0169&1\\
MMSU, paired &300&228&244&23/7&0.0052&21\\
\bottomrule
\end{tabular}
\end{table}

\begin{figure}[!tb]
\centering
\begin{tikzpicture}[x=.46cm,y=0.68cm,font=\small]
\foreach \pos/\name/\gain/\loss in {3/BBH/25/19,1.8/OBQA/17/5,0.6/MMSU/23/7}{
 \node[anchor=east] at (-6.6,\pos) {\name};
 \fill[navy] (-\loss/4,\pos-.26) rectangle (0,\pos+.26);
 \fill[valcyan] (0,\pos-.26) rectangle (\gain/4,\pos+.26);
 \node[anchor=east] at (-\loss/4,\pos) {\loss};
 \node[anchor=west] at (\gain/4,\pos) {\gain};
}
\draw[ink] (0,.12)--(0,3.55);
\node[navy] at (-2.55,4) {New errors};
\node[sea] at (3.1,4) {Corrected errors};
\end{tikzpicture}
\caption{Counts of discordant pairs when switching from low to high.
The number of evaluated items differs by task.}
\label{fig:reasoning-pairs}
\end{figure}
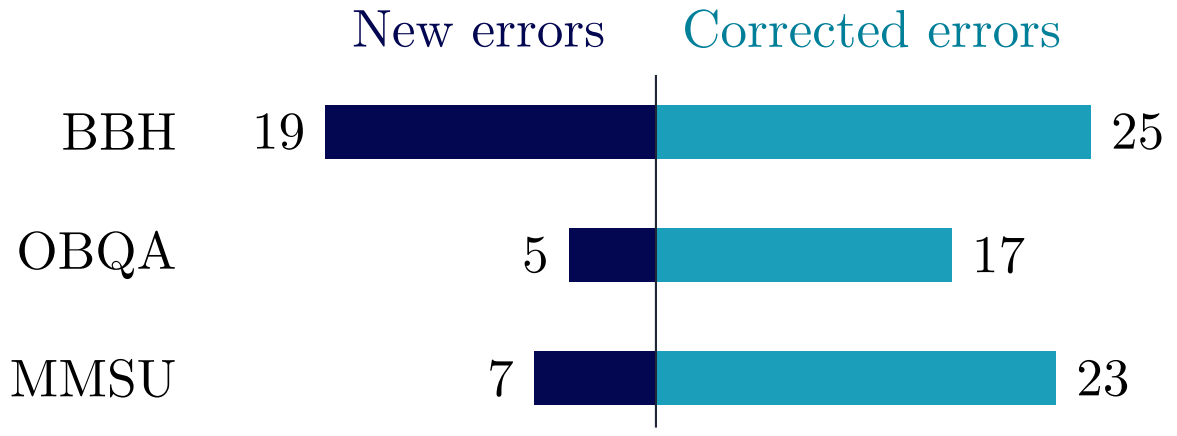

Higher effort changes overall BBH accuracy by 0.60 percentage points
(\tabref{tab:reasoning-effort}),
despite changing correctness on 44 items (\figref{fig:reasoning-pairs}).
Sports decreases from 216 to 213. The other categories together gain nine.
The high-effort results
are 955/1,000 (95.50\%) on BBH and 428/455 (94.07\%) on OBQA. They overlap
with 935/976 and 423/439 correct answers of the earlier \low{} text
controls. These overlaps are \emph{not} matched-effort retention estimates.

On the paired MMSU panel, accuracy rises from 76.00\% to 81.33\%.
Median measured generation time rises from 1.171 to 2.173 seconds, with
eight versus 21 forced closures. This timing starts with available acoustic
embeddings and excludes waveform encoding and synthesis. It is not
conversational latency. The later 2,447 questions yield 1,989 correct,
for 2,233/2,747 overall (81.29\%). The 60-item pilot that motivated this
comparison had yielded 55/60 (91.67\%), over ten points higher. Selecting
settings on that pilot would have given a misleading performance estimate.

\key{Additional training.} In an exploratory continuation with 512
student-rollout updates, focused BBH at \low{} effort moves from 949 to
944 ($21/26$), and OBQA stays at 416 ($9/9$). This particular continuation
does not improve the pair of tasks. It is not a reproduction or a rejection
of weighted on-policy methods \cite{cord}.

\breakpage
\section{Comparisons with other speech systems}
\begin{table*}[!t]
\centering\small
\caption{Accuracy (\%). We separate the 2,747-item MMSU subset from the
3,074-item benchmark. Sports focus applies only to BBH. The two low-effort
rows share one OBQA run. Dashes indicate no corresponding measurement.}
\label{tab:external}
\begin{tabular}{lrrrr}
\toprule
System & BBH & OBQA & MMSU & MMSU subset\\
\midrule
\multicolumn{5}{l}{\textit{Published VoiceBench scores \cite{board}}}\\
Launa V1 &95.90&95.82&88.94&---\\
BR-Voice-Reasoner &90.40&96.00&85.70&---\\
LFG-3 &92.20&94.73&85.52&---\\
NVIDIA Nemotron 3 Nano Omni 30B A3B &91.10&92.97&82.30&---\\
Qwen3-Omni-30B-A3B-Thinking &88.90&94.30&83.00&---\\
Whisper-v3-large + GPT-4o &87.20&92.97&81.69&---\\
GPT-4o-Audio &84.10&89.23&80.25&---\\
Qwen3-Omni-30B-A3B-Instruct &80.40&89.70&68.10&---\\
\midrule
\multicolumn{5}{l}{\textit{Our development runs, S320}}\\
SherryOmni, \low{}, standard category prompts &90.90&91.43&---&---\\
SherryOmni, \low{}, sports focus &94.90&91.43&---&---\\
SherryOmni, \high{}, sports focus &95.50&94.07&---&81.29\\
\bottomrule
\end{tabular}
\end{table*}

Launa V1 reports 95.90\% on BBH with twelve fixed demonstrations
(\tabref{tab:external}). Our focused \high{} run scores 0.40 percentage
points lower. Both protocols
use twelve examples, but we have not matched the examples, prompts or
decoding budgets. Against Qwen3-Omni Thinking, the numerical gap changes
direction across tasks: $+6.60$ points on BBH and $-0.23$ on OBQA. We
have no paired predictions for these published rows, so we cannot test
the differences for significance.

\subsection{Direct speech versus transcription on the same questions}
\begin{table}[!htb]
\centering\small
\setlength{\tabcolsep}{3pt}
\caption{Correct answers with a common language backbone. BBH uses the
original twelve-shot pilot without sports focus. These 160 items also
appear in the 1,000-item results.}
\label{tab:transcription}
\begin{tabularx}{\linewidth}{@{}Lrr@{}}
\toprule
Input to Qwen4 at \low{} effort & \shortstack[r]{BBH pilot\\/ 160} & \shortstack[r]{OBQA\\/ 455}\\
\midrule
Reference text &155&439\\
Cohere transcription &139&431\\
Continuous, 12.5 Hz, 6,000 updates &141&410\\
Continuous, 6.25 Hz, 6,000 updates &143&418\\
Continuous, 6.25 Hz, S320 &148&416\\
\bottomrule
\end{tabularx}
\end{table}

On the pilot (\tabref{tab:transcription}), S320 answers nine more questions
correctly than the transcription cascade. On OBQA it answers fifteen fewer.
Doubling the acoustic rate also fails to improve either score at 6,000 updates. These
results favor retaining the cascade as a baseline for future comparisons.

\breakpage
\subsection{Held-out comparison of the two acoustic interfaces}\label{sec:sealed}
We froze the aligned 6,000-step adapter, S320 projector, task prompts,
decoding settings and scoring code before inference. The reserved panel
contains 16 MMSU questions from each of 12 subjects and 32 SD-QA questions
recorded in 11 English accents. The latter contribute 352 recordings but
only 32 independent questions. We inspected interim aggregates without
changing the protocol or stopping early.

Both arms use the same encoder states, greedy \low{} decoding and fresh
contexts. We alternate which projector runs first. For MMSU we use the
letter-only instruction in \hyperlink{task-details}{Task details and provenance}
and reject invalid choices. For SD-QA we request the shortest correct
name or phrase and compare it to
one reference after Unicode normalization, case folding and removal of
punctuation. This test penalizes alternative phrasings and differs from
the VoiceBench language-model judge.

\begin{table*}[!t]
\centering\small
\caption{Correct answers on the reserved panel. Typed answers matched
across arms. Each SD-QA question has equal weight because all 11 accents
are present. Changes use unrounded proportions.}
\label{tab:held-out}
\begin{tabular}{lrrrr}
\toprule
Task & Typed & Aligned & S320 & Change (points)\\
\midrule
MMSU, 192 questions &172&154 (80.21\%)&148 (77.08\%)&$-3.13$\\
SD-QA, 352 recordings &99&89 (25.28\%)&87 (24.72\%)&$-0.57$\\
\bottomrule
\end{tabular}
\end{table*}

Our decision rule required a positive paired MMSU gain with two-sided
exact McNemar $p<0.05$, no decline in mean SD-QA accuracy and identical
typed responses. S320 failed the first two conditions (\tabref{tab:held-out}).
On MMSU it fixed seven errors and introduced thirteen ($p=0.263$). Both arms produced
valid choices throughout. Of the 172 correct typed answers, the aligned
adapter retained 150 and S320 retained 144. The result provides
insufficient evidence for either superiority or equivalence.

On SD-QA, S320 increased the number of correct accents on three questions,
decreased it on four and left it unchanged on 25. We make no inference
from treating the 352 recordings as independent observations. Even the
text control matched only 99 references, so the low absolute scores
cannot be attributed solely to the acoustic interface.

\key{Implication for model selection.} The seven additional BBH answers
after distillation did not predict an improvement on the reserved panel.
We keep the aligned adapter as the reference for future input experiments.
The interaction results describe S320, which was already deployed before
this comparison.

\breakpage
\subsection{Speech during an ongoing response}\label{sec:replay}
We replayed 16 Spanish destination requests, each rendered by three
synthetic speakers. For each of the 48 recordings we randomized the order
of three input paths and kept the output voice fixed across paths. Each
of six output voices covered eight recordings. We used the same destination
instruction and \low{} effort with the runtime's conversational sampling.
The 144 turns completed with visible text and audio.

\key{Manual.} Submit the complete recording in a single message.

\key{Gated.} Stream the same recording in 20 ms frames followed by silence.
The voice gate commits a segment after detecting the end of speech.

\key{Overlap.} Start a spoken travel explanation, then submit the target
recording 0, 200 or 500 ms after receiving the first audio block (16 cases
per offset). We changed the instruction from explaining to extracting the
destination. The system had to cancel the first turn and answer the next.
This tests interruption handling with a prescribed task switch. It does
not test whether the model can infer the user's intent to interrupt.

\begin{table}[!htb]
\centering\small
\setlength{\tabcolsep}{3pt}
\caption{Time from manual submission or receipt of the input commit
event to the first response PCM block. Gated and overlap timings exclude
the wait for endpoint detection. We normalize case, accents, punctuation
and whitespace before comparing the full answer to the expected name.}
\label{tab:replay}
\begin{tabular}{@{}lrrr@{}}
\toprule
Input path & \shortstack[r]{Exact\\destination} & \shortstack[r]{First PCM\\median} & \shortstack[r]{First PCM\\p95}\\
\midrule
Manual &32/48 (66.7\%)&3.05 s&6.74 s\\
Gated &30/48 (62.5\%)&3.55 s&8.09 s\\
Overlap &31/48 (64.6\%)&3.59 s&7.52 s\\
\bottomrule
\end{tabular}
\end{table}

Manual and overlapping turns both succeeded on 25 recordings and both
failed on ten. Seven manual successes became errors and six manual errors
became successes. The one-answer net difference masks 13 changes in
correctness. Sampling, segmentation and turn history can all contribute.
The three renderings of a request share its wording. We treat this as a
descriptive replay test.

The client received a clear signal in all 48 overlap trials. Median
clip-start-to-clear time was 63 ms and the 95th percentile was 297 ms.
This interval includes any leading silence in the recording. The median
wait for new audio after commit was 3.59 seconds (\tabref{tab:replay}).
A fast clear signal therefore coexisted with a much longer wait for the next answer.

\breakpage
\section{Transfer to human speech with S320}
\begin{table*}[!t]
\centering\small
\caption{Selected MINDS-14 recordings \cite{minds}, 14 banking intents
per locale. We use 10 examples per intent for Spain and three elsewhere.
The same question is presented separately as speech and as text.}
\label{tab:human-speech}
\begin{tabular}{lrrrrr}
\toprule
Recording locale & $N$ & Speech & Text & Both correct & Speech accuracy\\
\midrule
Spanish (Spain)&140&134&137&133&95.71\%\\
English (US)&42&40&38&37&95.24\%\\
Portuguese (Portugal)&42&36&40&35&85.71\%\\
French (France)&42&35&42&35&83.33\%\\
Italian (Italy)&42&32&40&32&76.19\%\\
German (Germany)&42&27&40&27&64.29\%\\
\bottomrule
\end{tabular}
\end{table*}

Under \low{} effort, Spanish retains 133/137 (97.08\%) correct text
decisions (\tabref{tab:human-speech}). The four text-only successes and one
audio-only success are hidden by the net difference of three. The intent descriptions are in
Spanish for Spain and in English for all other locales. The panels differ
in size and speakers and are not parallel translations. We do not infer
a language ranking or general proficiency from these numbers.

\section{Proposed evaluation of full-duplex turn taking}
The banking recordings contain complete requests. To evaluate turn taking,
we propose replaying the same response with different listener utterances
at matched positions. The following tests are proposed work.

\key{Acknowledgment.} A listener briefly signals agreement. Measure
how often the system cuts off the answer unnecessarily, and whether it
repeats words when it resumes.

\key{Correction.} A listener changes a premise while the model speaks.
Compare the revised answer against a complete-turn control with the same
recording, prompt and decoding settings. Record both the raw input and
the segment passed to the encoder to localize any lost words.

\key{Request to stop.} Measure the interval from annotated speech onset
to the final audible sample. Record gate activation, cancellation and
client playback separately. Report the median and 95th percentile across
speakers, overlap positions and playback conditions.

In each case, compare the next turn's history with the portion of the
answer that the client confirms it played. A follow-up question can then
test whether Qwen4 assumes that the user heard words still in the queue
when the interruption occurred.

\breakpage
\section{Compute cost and throughput}
We estimate \textbf{EUR 360.00} for 144 hours on one RTX
PRO 6000 Blackwell server. We extend the previously recorded container
uptime interval from December 18, 2026 at 06:41 UTC through December 24
at 06:41 UTC as a proxy for rental time. At EUR 2.50 per hour including
idle time, this includes later dialogue adaptation, function-selection
experiments, native evaluation and serving. This is an estimate, not a
provider invoice or the cost of training alone. Earlier rentals, storage
charges and any billing differences are excluded. The server remained
active at the cutoff, so its eventual total will be higher.

\subsection{What does a higher acoustic rate buy?}
Both alignment runs used the same 24,000 recordings and 6,000 optimizer
updates. We read the elapsed time at update 6,000 from each training log.
Throughput counts recordings, irrespective of duration.

\begin{table*}[!t]
\centering\small
\caption{Single-server alignment runs. Peak memory is the reported
allocation. Costs use unrounded elapsed times.}
\label{tab:alignment-cost}
\begin{tabular}{lrrrrr}
\toprule
Acoustic rate & Seconds & Peak GiB & Clips/hour & EUR/1,000 clips & EUR/run\\
\midrule
6.25 Hz &19,919.58&77.21&4,337&0.576&13.83\\
12.5 Hz &22,276.61&80.04&3,879&0.645&15.47\\
\bottomrule
\end{tabular}
\end{table*}

Doubling the acoustic rate added 39 minutes and 17 seconds (11.8\%) and
2.83 GiB of peak memory (\tabref{tab:alignment-cost}). The extra EUR 1.64
bought lower validation cross-entropy, but the full-rate model lost eight OBQA answers and two
BBH pilot answers relative to the paired-frame model. We observed one
run per rate, so these timings do not estimate run-to-run variance.

The two alignment runs account for 11.72 hours (EUR 29.30) within the
rental window. The remaining 132.28 hours (EUR 330.70) include setup,
other experiments, evaluation, serving and idle time. Only the 6.25 Hz
run supplied the initial weights for S320.

The later \texttt{transfer210} training log reports 4,130.13 seconds
at update 1,000, equivalent to EUR 2.87 at the same hourly rate.
This logged interval is not the whole experiment's cost: data preparation,
initialization, evaluation, retries and idle time are not included.

\subsection{Generation time per additional correct answer}
On the same 300 MMSU questions, we summed the recorded generation
times for each effort level. These intervals start with acoustic embeddings
already available. Their price equivalents assume sequential execution.

\begin{table}[!htb]
\centering\small
\setlength{\tabcolsep}{3pt}
\caption{Generation time only. These estimates are already included in
the rental window and must not be added to it.}
\label{tab:generation-cost}
\begin{tabular}{lrrrr}
\toprule
Effort & \shortstack[r]{Correct\\/ 300} & Median (s) & Total (s) & \shortstack[r]{EUR\\equivalent}\\
\midrule
Low &228&1.171&914.29&0.635\\
High &244&2.173&1,409.75&0.979\\
\bottomrule
\end{tabular}
\end{table}

High effort took 54.2\% more aggregate time (\tabref{tab:generation-cost}).
It fixed 23 errors and introduced seven, for a net gain of 16. The additional 495.46 seconds
amount to 31.0 seconds or EUR 0.0215 per net gain on this panel. That
ratio describes a batch of questions. A caller experiences the latency
of an individual turn, including those whose answer does not improve.

\section{SherryOmni 1.0: who is speaking?}\label{sec:native}
The historical S320 model could transcribe a short Spanish question
about the assistant's name yet fail to answer it in conversation.
The distinction between \utterance{te llamas} and \utterance{me llamo}
changes the appropriate answer even when the topic is unchanged.
We therefore trained the acoustic interface to predict answers alongside
transcripts. The final acoustic checkpoint is \texttt{transfer210}
at step 1,000. \tabref{tab:lineage} traces its training history.

\begin{table}[!htb]\centering\small
\caption{Acoustic checkpoints in training order. Each row continues
from the preceding row.}\label{tab:lineage}
\begin{tabularx}{\linewidth}{@{}lL@{}}
\toprule
Checkpoint & Role in SherryOmni 1.0\\
\midrule
S320 & Initial speech alignment\\
\texttt{human157} & Human Spanish speech and dialogue replay\\
\texttt{focus166} & Speaker roles and short replies\\
\texttt{transfer210} & \textbf{Final, step 1,000.} Transfer of text decisions to speech\\
\bottomrule
\end{tabularx}
\end{table}

\subsection{From transcription to role contrasts}
Starting from S320, we trained \texttt{human157} for 200 updates with
600 human Spanish examples and 200 dialogue turns. We reloaded this
checkpoint and continued for 199 updates to produce \texttt{focus166}.
Each batch paired three
human recordings from the Spanish training pool with one answered turn.
Each auxiliary transcription contributed 0.15 of the loss. The answer
and its end marker contributed 0.55. We used the dialogue template with
reasoning disabled. Peak learning rates were $7\times10^{-6}$ for the
projector and $9\times10^{-7}$ for the rank-eight attention updates.
The same 14,948,352 parameters were trainable throughout these two runs.
We froze the base encoder, Qwen4 and speech output.

The second run used 597 replay examples and 199 turns: 160 targeted
examples rendered with three synthetic voices, 16 English dialogues
and 23 Spanish history examples. Of the 160, 53 lasted under a second.
Only five of 48 assistant-name examples lasted at most 800 ms, compared
with six of eight greetings. Duration may therefore cue intent. We
reserved eight different formulations rendered with a fourth voice.
We excluded the two personal recordings from fitting and checkpoint
selection and filtered exact normalized reserved questions from training.
Their failure motivated the experiment, so they are diagnostic cases.

\begin{table}[!htb]\centering\small
\setlength{\tabcolsep}{3pt}
\caption{Teacher-forced validation after reloading the selected weights.
Lower loss need not change even the first token of the answer.}
\label{tab:validation-loss}
\begin{tabularx}{\linewidth}{@{}Lrrrr@{}}
\toprule
Panel & Items & \shortstack[r]{Initial\\loss} & \shortstack[r]{Step\\199} & \shortstack[r]{First token\\correct}\\
\midrule
Role contrasts &8&0.96546&0.42157&3 to 6\\
Short Spanish &8&0.93148&0.65209&0 to 1\\
Spanish dialogue &12&0.68422&0.53167&7 to 7\\
English dialogue &12&0.43867&0.32141&10 to 10\\
\bottomrule
\end{tabularx}
\end{table}

We weighted normalized losses in the order shown in \tabref{tab:validation-loss}
by 70, 15, 10 and 5 percent.
We required improved contrast loss and rejected degradation above 22\%
on any prior panel. Step 199 reproduced the recorded losses after reload.
Its 389 FP32 tensors replace the corresponding acoustic parameters
directly.

\artifactid{Acoustic SHA-256}{a44cab1125b2d444bbac4ca771718b71cfeefd1cfdd6a41823121a4105974cb2}

\breakpage
\subsection{Native inference and paired reasoning tests}
The current deployment schedules three stages in vLLM-Omni.
SherryThinker projects continuous FastConformer states into Qwen4's
32K context. It uses paged attention and prefix caching with speculative
multi-token prediction disabled. SherryTalker retokenizes committed
visible text with its own vocabulary. Code2Wav streams five-frame
blocks with 25 frames of left context. A turn ending in reasoning alone
produces no speech. The original six speaker vectors and speech weights
are unchanged. Clients use the OpenAI-compatible chat endpoint.

We tested \texttt{human184}, a separate branch from
\texttt{focus166}. It ran for 48 updates with 144 human replay
examples. Its 48 answered turns included 11 short Common Voice clips
and ten questions over five new human introductions from YODAS, with
the remaining turns drawn from dialogue rehearsal. We evaluated step 24.
Offline transcription helped screen recordings. No transcript enters
the inference path.

\begin{table*}[!t]\centering\small
\caption{Correct answers at \low{} effort. Only the two native rows
enter the two-sided exact McNemar tests. MMSU uses the development
subset, distinct from both the 2,747-item and 192-item panels.}
\label{tab:native-paired}
\begin{tabular}{lrrr}
\toprule
Checkpoint and executor & MMSU (300) & OBQA (455) & BBH (1,000)\\
\midrule
S320, historical &228 (76.00\%)&416 (91.43\%)&949 (94.90\%)\\
\midrule
\textbf{focus166}, native &226 (75.33\%)&421 (92.53\%)&944 (94.40\%)\\
human184, native &227 (75.67\%)&424 (93.19\%)&944 (94.40\%)\\
\midrule
Candidate wins / losses &12 / 11&7 / 4&20 / 20\\
Exact paired $p$ &1.0000&0.5488&1.0000\\
\bottomrule
\end{tabular}
\end{table*}

Both native runs used the same 1,755 spoken inputs, original prompts,
greedy decoding and an 832-token budget. BBH retained the twelve fixed
demonstrations, task instructions and name-first sports instruction.
We independently rescored visible text with the pinned VoiceBench
parser, counting unparseable answers as wrong without random guesses.
The focus166 model had 10, one and two such answers in table order.
The candidate gained four net answers (\tabref{tab:native-paired}). No task showed a statistically
significant difference. Equal BBH totals conceal 40 changes in correctness.
These three tasks do not determine an overall rank.

After 250 candidate OBQA answers, a batch of unequal-length waveforms
reached the acoustic encoder as a list where it expected a tensor.
We preserved completed answers and retried outstanding requests serially.
All items were scored once. The failure remains unresolved and the runs
cannot support a throughput comparison.

\breakpage
\subsection{Short speech and interruption}
With reasoning off, S320 answered a single 800 ms Spanish question
about the assistant's name correctly in 0/4 native decodes versus 4/4
for \texttt{focus166} (greedy and seeds 11, 23 and 71). We then crossed
16 fixed recordings with the three seeds and two efforts (96 requests).
Median time to complete text rose from 183 ms to 580 ms with \low{}.

\begin{table}[!tb]\centering\small
\setlength{\tabcolsep}{3pt}
\caption{Selected probes and a separate mixed-input control. The last
two rows use written follow-ups to three reserved human introductions.
Seeds repeat recordings. Nine decodes do not represent nine speakers.}
\label{tab:short-probes}
\begin{tabularx}{\linewidth}{@{}Lrrr@{}}
\toprule
Input and expected response & \shortstack[r]{focus166\\off} & \shortstack[r]{focus166\\low} & \shortstack[r]{human184\\low}\\
\midrule
470 ms greeting: respond &0/3&2/3&3/3\\
710 ms relationship: ask whom &0/3&3/3&2/3\\
\midrule
Spoken introduction: user name &6/9&8/9&9/9\\
Spoken introduction: assistant name &9/9&9/9&9/9\\
\bottomrule
\end{tabularx}
\end{table}

One introduction accounts for the entire user-name difference (\tabref{tab:short-probes}).
The candidate also answered a question about a pool as if it concerned
a kitchen at all three seeds. We therefore continued training from
\texttt{focus166}, not \texttt{human184}, and retained \low{} effort
for conversation. This choice reflects the observed trade-off,
not evidence of superiority across speakers.

\key{First audio.} With the default Dave voice and \low{} effort, the
client received correct visible answers and non-silent audio on six
replays of the name question (three after a greeting) and three of the
greeting. Submission to first PCM ranged from 462 to 806 ms (median
559 ms). This clock excludes endpoint detection and playback buffering.

\begin{figure}[!htb]\centering
\begin{tikzpicture}[x=1.65cm,y=.58cm]
\draw[dashed,navy] (1.5,.4)--(1.5,3.55);
\foreach \y/\name/\a/\b/\c in {3/First/1.16/1.39/1.25,2/Second/1.26/2.41/3.46,1/Recovery/1.21/1.63/1.62}{
\node[left,font=\small] at (0,\y) {\name};
\draw[gray!25] (0,\y)--(3.6,\y);
\fill[ink] (\a,\y+.17) circle (2pt);
\fill[sea] (\b,\y) circle (2.5pt);
\draw[navy,thick] (\c,\y-.17) circle (2pt);}
\foreach \x in {0,0.5,1,1.5,2,2.5,3,3.5}
\node[font=\footnotesize] at (\x,0) {\x};
\end{tikzpicture}
\caption{Seconds from speech end to scheduled playback in muted Chrome.
From top to bottom within each row: focus166 off (black), focus166 low
(teal), human184 low (open). The dashed line marks the 1.5 s target.}
\label{fig:playback}
\end{figure}
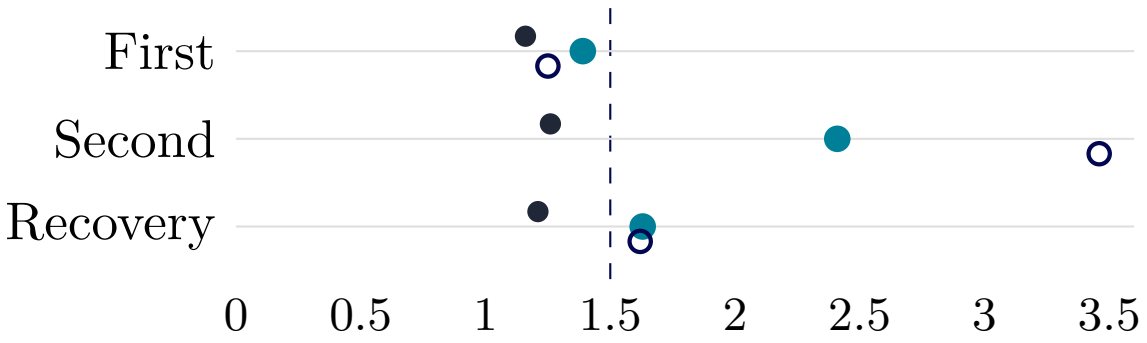

Synthetic input and fixed-answer instructions isolate timing from
semantic scoring. At \low{}, playback began after 1.39 and 2.41 s,
then 1.63 s after the recovery utterance (\figref{fig:playback}). Each run
attenuated playback once, cancelled once and recorded no scheduled gaps
or socket closures.
These are client events, not acoustic measurements at the loudspeaker.

\subsection{Exploratory spoken function selection}
We subsequently trained an acoustic candidate, \texttt{transfer210}, from
\texttt{focus166}, leaving the language model and speech decoder frozen.
We selected step 1,000 for SherryOmni 1.0. In a matched
20-utterance synthetic development panel, weather-function selection
increased from 4/8 to 8/8. Clock selection remained 8/8 and all four
unrelated requests avoided function calls in both models. Exact function
and city matches were 3/8 versus 7/8 for weather and 5/8 for clock in
both. Accent-normalized city scoring increased those totals to 4/8
versus 8/8 and 7/8 respectively. These small, repeatedly used panels
do not establish broad generalization.

On twelve additional synthetic Madrid recordings, the candidate selected
weather on all six weather requests and time on all six clock requests,
through both Chat Completions and Realtime. In a separate shopping-list
probe it selected the four intended functions from text and audio, but
the evaluation substituted reference histories after strict argument
mismatches. It is not an uninterrupted end-to-end success rate. Spoken
multi-turn comparison also omitted the requested temperature difference.
The native client executes the function and returns its result. These
tests did not query a live weather provider. With the revised Qwen4
template, the 20 selection outcomes and Madrid results were unchanged.
The model now gave the temperature difference by voice and text but
answered a spoken arithmetic question with 11 instead of 12.

\subsection{Selected configuration before weight fusion}
We replayed the same 1,755 inputs with the original task prompts, greedy
\low{} decoding and 832 tokens. With transfer210, automatic content
detection chose \texttt{string}. A tokenization probe placed audio first
for both input orders. Setting \texttt{--chat-template-content-format openai}
preserved both orders. With unchanged weights, BBH rose from 771 to
933/1,000 (198 gains, 36 losses, exact paired $p<0.0001$). Navigation
rose from 108 to 233/250 and empty BBH answers fell from 90 to four.
OBQA rose from 413 to 419/455. MMSU stayed at 233/300.

Relative to focus166, the corrected deployment gained 11 answers and lost
22 on BBH ($p=0.0801$), gained eight and lost ten on OBQA ($p=0.8145$),
and gained 17 and lost ten on MMSU ($p=0.2478$). These comparisons do not
establish equivalence. The tool probes above predate the format fix.

\breakpage
\subsection{How we trained and selected the speech interface}
The question for the last adaptation was whether a spoken request
would lead to the same decision as its written counterpart. For example,
asking for the time and asking for the weather can mention the same city
but require different functions. We used the written request as a
teacher input during training only. At inference the model receives
continuous speech embeddings without an intermediate transcript.

\key{Training mixture.} We constructed 600 synthetic function requests
covering weather, local time, air quality and pharmacies, 150 ordinary
answers or clarification cases and 150 follow-ups. We added 30 English
dialogues and 70 identity examples. We excluded Madrid and reserved
normalized questions from fitting. The six development groups each
contained eight separate clips. We checked for identical waveforms
across the synthetic training and development splits. This check cannot
exclude shared phrasing or speaker characteristics.

Each of 1,000 updates combined three human replay clips (3,000 in total)
and one dialogue example. Their respective loss weights were 0.15 per
clip and 0.55 for the dialogue. We trained 14,948,352 interface parameters
with the encoder backbone, Qwen4 and speech synthesis weights frozen.
Peak allocated GPU memory was 73.42 GiB.

\key{Decision loss.} For the 900 synthetic examples we located the first
token where the target and a competing completion differed. Let $m$ be
the speech model's target logit minus its competitor's logit there.
We minimized \eqnref{eq:decision-loss}.
\begin{equation}
  \begin{aligned}[b]
    &0.45 L_{\rm seq}+0.20 L_{\rm token}\\
    &\quad+0.15\log(1+\exp(1-m))\\
    &\quad+0.20\,g\,T^2 D_{\rm KL}(p_T\Vert q_T)
  \end{aligned}
  \label{eq:decision-loss}
\end{equation}
The two cross-entropies cover the full target and the decision token,
respectively. We averaged the divergence from text to speech over
teacher-forced target positions at $T=1.5$. The gate $g$ was one only
when the frozen text teacher preferred the target at the decision token.
The other examples used sequence cross-entropy.

\key{Selection.} We checked updates 100, 250, 500, 750 and 1,000 against
the starting interface. We required lower summed task loss, no net loss
of decision hits, at most one lost hit per task and at most a 10\%
loss increase on each retention control. We ranked eligible updates by
the weighted task and retention loss ratios (0.85 and 0.15), subtracting
0.002 per net hit gained. Update 1,000 ranked best. These decisions used
development data, not an independent test set.

\breakpage
\subsection{What the selected weights and serving tests establish}
\key{Checkpoint identity.} The file selected at step 1,000 of
\texttt{transfer210} contains 389 absolute FP32 tensors
(59,828,312 bytes including the header). We replaced the corresponding
interface tensors in memory without adding earlier updates again.

\artifactid{Tensor file SHA-256}{f42480197c8a47748bb3df9e66d402a82c59401aaea1e553c16e15a2ef010a9b}

\key{Function protocol.} The application supplies function schemas.
In one generation the model can answer, ask for clarification or emit
a call. The speech stage holds the preamble until that decision is
complete. Neither reasoning nor a call should produce audio. The client
assembles streamed arguments, validates the completed call, executes it
and returns the result with the matching call ID. A separate generation
with \texttt{tool\_choice=none} voices the answer. We tested one call at
a time, not parallel calls or guaranteed invocation.

\key{Paired integration checks.} We compared two development versions
of the vLLM-Omni server with matched weights, template and requests
within each comparison. The first revision passed 16 of 18 checks
versus 14 for the earlier server. With a one-token budget, reasoning
shown or hidden, Chat Completions now reported a length limit without
audio instead of HTTP 400. A subsequent comparison added ordinary JSON
with tools enabled and a repeated sentence probe. The revised server
passed 18 of 20 versus 15 for the earlier server. It produced audio for
a JSON object naming Madrid rather than treating it as a call. Two
checks used a prototype extension for inline audio in the Responses
API. They do not validate native Responses audio. We also tested
Realtime cancellation followed by a new response. These are protocol
checks, not independent samples of task accuracy.

Both servers twice answered \utterance{7} instead of calling the calculator
when only the system requested its use (streaming and non-streaming).
An explicit user instruction elicited \texttt{add(a=3,b=4)}. For the
same synthetic Spanish recording, the direct digit measured about
$-61$ dBFS RMS versus $-20$ dBFS when prompted for a complete sentence
with numbers in words. Six repeats used the same clip. Signal level
does not establish intelligibility.

\key{Dense export.} We proposed integrations for
\href{https://github.com/huggingface/transformers/pull/52381}{Transformers}
and \href{https://github.com/vllm-project/vllm-omni/pull/12975}{vLLM-Omni}.
The private BF16 snapshot
\texttt{valendra/sherryomni-1.0} bundles Qwen4 and its
host n-gram table, the Cohere encoder and projector, SherryTalker,
Code2Wav, six speaker vectors, both tokenizers and the chat template.
Public release remains subject to redistribution rights. We folded 192 attention updates
as $W+2BA$ in FP32 before BF16 storage, preserving biases and replacing
the five projector tensors. The resulting index contains 11,020 tensors
with 122,731,661,082 payload bytes. We verified each shard against the
index and loaded the acoustic weights strictly on CPU. In the original
graph, the residual was rounded separately before addition. A single
BF16 projection can therefore change the generated answer despite
algebraic equivalence in exact arithmetic.

\key{Additional Spanish evaluation.} We fixed a manifest before running
the exported model. The first panel repeats the 140 Spanish MINDS-14
clips in Section~7. For the second, we excluded the original panel and
earlier Spanish development and evaluation rows, matched normalized
transcripts and duplicate waveforms, and kept clips of at most 30 seconds.
This left 273 additional requests across 14 intents (7 to 28 per intent).
We compare each recording with its supplied transcript under the same
Spanish instructions. We require a single letter A through N, allowing
parentheses and a final period. We report pooled accuracy and the mean
of per-intent accuracies. This split checks new requests within one
corpus. It does not ensure speaker independence or exclude overlap
with component pretraining.

\subsection{Evaluation of the dense export}
We loaded the dense snapshot in vLLM-Omni with network access to the
model hub disabled. The original language shards shared local storage
with the source snapshot. No separate adapter file was loaded.
On two clean utterances (Spanish and English) and their noisy copies
at 10 dB SNR, the projected embeddings had cosine similarities of
0.999959 to 0.999967 with the unfused reference. The largest absolute
coordinate difference was 0.000687. Similar embeddings need not
produce identical answers in autoregressive decoding.

\begin{table*}[!t]\centering\small
\caption{Strict scoring of the same spoken inputs at \low{} effort.
Gains and losses are changes in correctness from the earlier unfused
build to the dense export. Two-sided exact McNemar tests use discordant
pairs. The serving revisions also differed.}
\label{tab:dense-export}
\begin{tabular}{lrrrrr}
\toprule
Task & Earlier build & Dense export & Gains & Losses & Paired $p$\\
\midrule
BBH & 933/1,000 & 938/1,000 & 23 & 18 & 0.533\\
OpenBookQA & 419/455 & 418/455 & 6 & 7 & 1.000\\
MMSU subset & 233/300 & 234/300 & 13 & 12 & 1.000\\
\bottomrule
\end{tabular}
\end{table*}

\begin{table*}[!t]\centering\small
\caption{Matched correct counts and six repetitions of the timing probe
per build. Snapshot size measures storage, not peak device memory.}
\label{tab:expert-quantization}
\begin{tabular}{lrrr}
\toprule
Measure & BF16 repeat & FP8 & NVFP4\\
\midrule
Snapshot size (decimal GB) & 122.75 & 70.08 & 55.99\\
BBH (1,000) & 937 & 932 & 920\\
OpenBookQA (455) & 418 & 422 & 422\\
MMSU subset (300) & 235 & 221 & 229\\
Spanish balanced (140), speech / text & 136 / 135 & 134 / 137 & 133 / 136\\
Spanish additional (273), speech / text & 262 / 265 & 258 / 265 & 262 / 265\\
First PCM, median (ms) & 653 & 507 & 491\\
First PCM, range (ms) & 593--677 & 498--511 & 485--529\\
\bottomrule
\end{tabular}
\end{table*}

Accuracy changed by at most 0.5 percentage points, but 41 BBH items
changed correctness (\tabref{tab:dense-export}). One BBH, one OpenBookQA
and nine MMSU responses reached the generation limit without a visible answer. All counted
as misses. These comparisons neither isolate the effect of BF16 rounding
nor demonstrate statistical equivalence.

\key{Speech versus text.} On the original Spanish panel the dense
model classified 136/140 requests correctly in each modality, with one
unique success per modality. On the additional panel it classified
262/273 (95.97\%) correctly from speech and 263/273 (96.34\%) from
text. Mean per-intent accuracies were 96.42\% and 96.56\%, respectively.
Speech alone succeeded on six requests, text alone on seven (exact
paired $p=1.00$). The similar totals conceal different errors.

\key{Timing probe.} With five-frame blocks and decode graphs enabled,
six consecutive requests using the same synthetic Spanish arithmetic
clip and a full-sentence instruction returned the first PCM in
471--497 ms (median 483 ms) and first text in a median 369 ms.
This measures client arrival after submission, not endpoint detection,
physical playback or performance across speakers. The digit-only
answer remained very quiet.

\subsection{How much accuracy survives expert quantization?}
We exported the same final acoustic checkpoint in three builds without
further training. BF16 is the reference. Both
mixed-precision builds retain the 894 adapted non-expert language tensors,
the fused acoustic interface and the speech generator. Both use an FP8
host n-gram table. The routed experts come from
\href{https://huggingface.co/Qwen/Qwen4-35B-A3B-FP8/tree/96ea0a8503cae69ab63ba4710bce595e50d2998e}{Qwen's FP8 release}
or \href{https://huggingface.co/nvidia/Qwen4-35B-A3B-NVFP4/tree/00b1f612ea8c24739c2fc38d010d92ce54349e22}{NVIDIA's NVFP4 release}.
NVFP4 applies four-bit weights and activations to the experts, not the
whole model. We enabled automatic expert kernel selection for NVFP4
because the inherited Triton backend did not support it.

The same BF16 weights scored 938/1,000 on BBH in the first run
(\tabref{tab:dense-export}) and 937/1,000 in the repeat
(\tabref{tab:expert-quantization}). We use the repeat because it ran
on the same GPU and serving revision as FP8 and NVFP4. We held
input order, prompts, two workers, greedy decoding, \low{} effort and
the 832-token limit fixed. The 2,581 requests per build include both
modalities of each Spanish item. A matched unfused run scored 938, 418
and 232 on BBH, OpenBookQA and MMSU, respectively. Fusion gained/lost
18/19, 6/6 and 12/9 answers (exact paired $p=1,1,0.664$).

Relative to BF16, FP8 gained/lost 23/28, 8/4 and 7/21 answers on the
three VoiceBench tasks in the order shown in \tabref{tab:expert-quantization} (two-sided exact McNemar
$p=0.576,0.388,0.0125$). NVFP4 gained/lost 24/41, 14/10 and 11/17
($p=0.046,0.541,0.345$). Neither nominal result below 0.05 survives
Holm correction across these six tests. Empty answers counted as errors.
NVFP4 reduced storage by 54.4\% but lost 1.7 percentage points on BBH.
Its identical additional speech total masks four gains and four losses.

All builds passed 18/20 API checks and missed automatic calculator
selection in both streaming modes. The earlier BF16 median of 483 ms
was lower than either mixed-precision median. A single repeated clip
and changes in serving kernels cannot establish a general latency benefit.

\section{Limitations}
These experiments use development panels repeatedly for model selection.
The focused sports prompt was informed by category errors. The fixed
demonstrations and metadata routing must accompany any comparison.
Overlap checks reduce direct reuse but cannot detect every paraphrase or
establish what the pretrained components have seen. The 32-recording
transcription check has limited precision. We do not quantify uncertainty
over training seeds or compare energy, throughput or hardware-normalized
cost against other systems.

The 48 overlapping clips cover 16 requests in a single domain. We have no
listener ratings, echo-controlled microphone trials or distribution of
physical playback latency. The warm typed timings omit endpoint detection.

\section{Future work}
\key{Turn taking.} Compare the current cancellation rule with a policy
that uses incoming speech and the audible response prefix to choose
between continuing, yielding and revising. Use the matched replays in
Section~8. Our targets are median audible stop time below 200 ms and
median time from the end of a spoken request to first PCM below 300 ms.
Report tail latency and false interruptions alongside both targets.

\key{Speech generation.} Compare visible text conditioning with a learned
projection of Qwen4 hidden states into SherryTalker. Hold speaker, answer
and chunk schedule fixed. Measure first PCM, word omissions and blinded
listener preferences for phrasing at chunk boundaries.

\key{Independent replication.} Collect fresh human recordings outside
the destination task. Include acknowledgments and corrections from the
same speakers. Compare both adapters with the same gate and decoding
policy. Reserve new questions for confirmation after any further tuning.

\section{Conclusions}
One GPU sufficed for acoustic adaptation and, separately, for serving
SherryOmni 1.0. Role contrasts and human replay corrected a specific
identity error, but short questions still exposed failures that high
scores on spoken multiple-choice tasks did not predict. We chose low
reasoning effort for conversation despite slower text completion.
Two of three scripted turns missed the 1.5 s playback target.
Preserving multimodal input order recovered 162 of the 173 lost BBH
answers in aggregate without retraining.

All three SherryOmni 1.0 builds use the acoustic interface selected at
step 1,000 of \texttt{transfer210} and the same speech generator.
Compared with BF16, NVFP4 reduced the snapshot from 122.75 to 55.99 GB.
It matched the 262 correct answers on 273 additional spoken Spanish
requests but answered 17 fewer BBH questions correctly.

For the input path, 6.25 Hz took less time and memory than 12.5 Hz and
answered more questions correctly on both matched panels. The selected
alignment run occupied only 3.8\% of the estimated 144-hour rental window.
Budgeting for that run alone would omit approximately EUR 346.17 on this server
through the stated cutoff.
At fixed instructions and effort,
projector distillation gained seven BBH answers but lost two on OBQA
and six on held-out MMSU. We found no evidence of improved generalization.

\breakpage

\section*{\hypertarget{reproduction-details}{Reproduction details}}
\key{Distillation data.} We draw from CommonsenseQA (434), GSM8K (355),
QASC (345), ARC-Easy (105) and ARC-Challenge (41) \cite{commonsense,gsm,qasc,arc}.
We normalize whitespace, reject questions over 68 words and check
normalized stems and eight-word overlaps against reserved and prior
evaluation material. For choice tasks, we retain the correct option and
sample three distractors before shuffling. We omit unsuitable option
references. GSM8K contributes numerical questions. The ground-truth
answer is not used as a distillation target. Four Piper voices render
the questions: US Bryce (288), British Alan (320), US Lessac (335) and
US LJSpeech (337). The two consecutive slices of the accepted pool
are $[2048,2304)$ and $[2304,3328)$, indexed from zero.

\key{MMSU.} We exclude reserved and pilot IDs, waveform matches and
question overlaps, including the earlier synthetic question and entity
manifests. Sorting IDs and shuffling with Python seed 136221 before
deduplicating normalized stems and waveforms reduces 2,770 candidates
to 2,747. The selection is not a random sample from the full benchmark.

\key{Availability.} The model and training manifests are private research
artifacts at the time of writing. We specify settings and hashes to identify
the runs, not to claim independent reproduction from public weights.

\key{Held-out protocol.} The SD-QA instruction was \instruction{Answer the question
with only the shortest correct name or phrase. Do not explain.} We
applied Unicode NFKC, case folding and whitespace joining of alphanumeric
runs. For MMSU we accepted a single option letter, optionally enclosed
in parentheses and optionally followed by a period. Neither method
uses an external judge. The reserved manifest and runner were frozen
before extraction.

\artifactid{Manifest SHA-256}{e6c0e8c50fd5d36f14926a14797eb9b577d1e8637617a049aff3ade8aef699d6}
\artifactid{Runner SHA-256}{efaa32e7036c06eee068ea036a88096c0d5a8370dcdbff78cc04d78e289ef4d0}

\breakpage
\section*{\hypertarget{task-details}{Task details and provenance}}
\tabref{tab:mmsu-by-subject} reports the MMSU results by subject.

\begin{table}[!htb]
\centering\footnotesize
\setlength{\tabcolsep}{2.5pt}
\caption{MMSU at high effort. Equal weighting of the twelve subjects yields
80.64\%, compared with 81.29\% when weighting each question equally.}
\label{tab:mmsu-by-subject}
\begin{tabular}{@{}lrr@{\hspace{9pt}}lrr@{}}
\toprule
Subject & Correct & Total & Subject & Correct & Total\\
\midrule
Biology &127&149&History &60&82\\
Business &172&211&Law &22&28\\
Chemistry &113&146&Other &395&511\\
Economics &223&248&Philosophy &218&280\\
Engineering &65&84&Physics &306&355\\
Health &290&359&Psychology &242&294\\
\bottomrule
\end{tabular}
\end{table}

\key{Prompts.} For MMSU: \instruction{Answer the multiple-choice question. Respond
with only the letter of the correct option: A, B, C, or D.} For OBQA:
\instruction{Answer the multiple choice question. Reply with only the letter A, B,
C or D.} For BBH, append \instruction{Reply only with the letter A or B.} for
hyperbaton or \instruction{Reply only with Yes or No.} otherwise. The focused
condition inserts the instruction from Section 5.2 before the sports
answer format. The uniform control appends \instruction{If asked about sports
plausibility:} followed by the same focus instruction and \instruction{Reply only
with Yes or No, or with the letter A or B for a choice between two options.}

\noindent\begin{minipage}{\columnwidth}
\setlength{\parskip}{2pt}
{\footnotesize\bfseries Revisions and SHA-256 digests}\par
\artifactid{VoiceBench evaluator}{b56154172f2a57a43d29005de7d0471d748d70d1}
\artifactid{VoiceBench data}{b02edcef1330480be3a11bd6f7434ac32f05ad08}
\artifactid{Cohere checkpoint}{e7a14c47621a0b2f905fe22e42f601ac0e218201}
\artifactid{MINDS-14 data}{40ce77cb32a384e4d50a568e1ec39ac804019d33}
\artifactid{BBH prefix}{85259fb818236b2f4dfafc3ae62a3d7882f33eb98fd5cfda553bcf668707118c}
\artifactid{Aligned adapter}{b83975c9d8b40d64f58000718c3eff96181b79b5dcb28f8eb0ca775fa3b71afd}
\artifactid{S320 projector}{065bfa5702811bf1dba7193c482c669f0c1b27d3112cc6928bf1b998499d30b3}
\artifactid{MMSU manifest}{e16408a82979478405ed68714db7495af7ef28bf703c21c10e54d7bf896451d9}
{\footnotesize S320 replaces only the projector tensors in the aligned adapter.\par}
\end{minipage}\par

\section*{CRediT authorship contribution statement}
\textbf{Jos\'e Carlos Garc\'ia Ortega:} Conceptualization, Funding acquisition,
Methodology, Software, Investigation, Validation, Visualization,
Writing -- original draft.

\textbf{Marta Barea-Sep\'ulveda:} Conceptualization, Funding acquisition,
Supervision, Investigation, Writing -- review \& editing.

\section*{Acknowledgments and disclosure}
We thank the Qwen Team at Alibaba for releasing Qwen4-35B-A3B \cite{qwen},
the base model for SherryOmni, and Cohere Labs for releasing Cohere
Transcribe 2.0 \cite{cohere}, whose encoder we adapted for speech input.
We are grateful to the vLLM-Omni and Piper contributors for their work
on model serving and speech synthesis, to the VoiceBench team for its
evaluation tools, and to the researchers who made their datasets available
for training and evaluation. We also thank the NVIDIA Inception program
and the BSC AI Factory for their support of Valendra Tech S.L.

The authors used generative AI tools to assist with software development,
running experiments, analyzing results, and drafting the manuscript.
Both authors are affiliated with Valendra Tech S.L. and are listed in
order of contribution.

\end{document}